\documentclass[letterpaper,10pt,journal,twoside]{IEEEtran}

\IEEEoverridecommandlockouts                              

\usepackage{graphics} 
\usepackage{algorithmic}
\usepackage{epsfig}
\usepackage{mathptmx}
\usepackage{times} 
\usepackage{amsmath} 

\usepackage{amssymb}
\usepackage{amsfonts}
\usepackage{xcolor}
\usepackage{float}
\usepackage{siunitx}
\usepackage{booktabs}  
\usepackage{threeparttable}
\usepackage{lineno}
\usepackage{tabularx}
\usepackage{makecell}
\usepackage{hyperref}

\usepackage{colortbl}
\usepackage{multirow}
\newcolumntype{Y}{>{\centering\arraybackslash}X}

\UseRawInputEncoding
\newcommand{\NA}{\textemdash}
\renewcommand{\arraystretch}{1.1}
\usepackage[
  top=22.0mm,
  bottom=16.0mm,
  left=17.5mm,
  right=17.5mm
]{geometry}

\title{\LARGE \bf
OpenCDA-MARL: A Unified Benchmarking Framework for Cooperative Autonomous Intersection Management with Multi-Agent Reinforcement Learning
}

\author{Lihao Guo$^{1}$, Louis Liu$^{1}$, Jiahao Tang$^{1}$,
        Bo Liu$^{1}$ and Siyang Cao$^{1,*}$
\thanks{Manuscript received: September 16, 2025; Revised: February 5, 2026; Accepted: January 26, 2026.}
\thanks{This article was recommended for publication by Associate Editor S. Ha and Editor J. Kober upon evaluation of the reviewers' comments. This work was supported by the University of Arizona.}
\thanks{\copyright~2026 IEEE. Personal use of this material is permitted. Permission from IEEE must be obtained for all other uses, in any current or future media, including reprinting/republishing this material for advertising or promotional purposes, creating new collective works, for resale or redistribution to servers or lists, or reuse of any copyrighted component of this work in other works. This is the accepted manuscript. The final version is published in IEEE Robotics and Automation Letters, vol.~11, no.~4, pp.~4291--4298, April 2026, and is available at \url{https://ieeexplore.ieee.org/document/11396022}.}
\thanks{$^{1}$ Lihao Guo, Louis Liu, Jiahao Tang, Bo Liu, and Siyang Cao are with the Department of Electrical and Computer Engineering, University of Arizona, Tucson, AZ, USA {\small (e-mail: leolihao@arizona.edu; liu.louis91@gmail.com; jiahaotang@arizona.edu; boliu@email.arizona.edu; caos@email.arizona.edu)}}%
\thanks{$^{*}$Corresponding author: Siyang Cao.}
\thanks{Digital Object Identifier (DOI): \href{https://doi.org/10.1109/LRA.2026.3664656}{10.1109/LRA.2026.3664656}.}
}

\usepackage{fancyhdr}
\newcommand{\RAheadfont}{\normalfont\scriptsize}

\begin{document}

\maketitle
\thispagestyle{fancy}

\begin{abstract}

Single-vehicle autonomy remains constrained by perception errors and uncoordinated maneuvers, resulting in avoidable collisions and throughput losses at intersections.
Cooperative Driving Automation (CDA) offers substantial gains, yet fragmented toolchains hinder progress: industry develops closed systems, while academic studies rely on simplified simulators that lack realistic dynamics.
We introduce OpenCDA-MARL, an open-source extension of OpenCDA that transforms the high-fidelity CARLA simulator into a unified benchmarking platform for autonomous intersection management (AIM). The framework provides a modular multi-agent reinforcement learning (MARL) API enabling reproducible training and comparison of cooperative policies under identical physical conditions. Building upon OpenCDA's integration and scenario managers, OpenCDA-MARL provides an additional MARL Adapter Interface layer, along with MARL scenario and environment managers for custom traffic conditions, performance tracking, baseline agents, and standard MARL algorithms, to support a comprehensive MARL evaluation suite in AIM.
Key innovations include: (1) a 43-dimensional TTC-augmented observation model providing proactive collision awareness via physics-based trajectory prediction; (2) a cooperative yielding reward that incentivizes speed reduction when neighboring vehicles face collision risk; and (3) an LSTM-based multi-agent context encoder that captures spatiotemporal traffic interactions using distance-sorted agent sequences.
OpenCDA-MARL includes rule-based, behavior, and vanilla agents, along with MARL baselines (MATD3, MADQN, MAPPO, MASAC) implemented under centralized training with decentralized execution. 
Evaluations using standardized metrics show that MASAC achieves perfect success at light traffic and maintains strong performance under heavy congestion (300 vph), substantially outperforming rule-based baselines. OpenCDA-MARL provides datasets, training scripts, and evaluation protocols to accelerate reproducible research toward safe and scalable CDA systems. Code is available at \url{https://github.com/radar-lab/OpenCDA-MARL}.

\end{abstract}

\section{INTRODUCTION}

The coordination of autonomous vehicles at unsignalized intersections remains one of the most challenging problems in Cooperative Driving Automation (CDA) \cite{6121907}.
Unlike signalized intersections governed by predetermined timing, unsignalized settings require multiple connected agents to negotiate priority, adjust speed, and resolve conflicts in real time through vehicle-to-vehicle (V2V) and vehicle-to-infrastructure (V2I) communication \cite{9678327}. 

As Connected and Autonomous Vehicles (CAVs) gain adoption, demand for Autonomous Intersection Management (AIM) frameworks that enable safe, efficient, and robust multi-agent decision-making continues to grow \cite{6082932,11016811}.

Traditional intersection controllers, whether rule-based or optimization-based, perform adequately under low-complexity traffic but degrade significantly when facing dynamic densities, heterogeneous driving behaviors, and real-time trajectory interactions \cite{10.5555/1622655.1622672,9939107}.

Deep Reinforcement Learning (DRL) presents a promising alternative by learning adaptive policies directly from interaction \cite{8569400,8461233}. However, progress in MARL for AIM has been limited by the lack of realistic, reproducible, and standardized simulation environments.

Most existing MARL studies rely on oversimplified simulators that omit critical real-world factors such as high-fidelity vehicle dynamics, realistic sensing, communication delay, mixed autonomy, and environmental uncertainties \cite{11016811,8715479}. These simplifications hinder generalization, producing policies that fail under realistic traffic variations or imperfect information \cite {10.1145/3180155.3180220, PhysRevE.62.1805}. The absence of a high-fidelity, open-source MARL benchmark has therefore slowed progress toward scalable and deployable AIM solutions.

To address this gap, we introduce \textbf{OpenCDA-MARL}, a modular extension of the OpenCDA cooperative driving platform that integrates CARLA's realistic vehicle, sensor, and communication models into a unified benchmark for MARL-based intersection coordination \cite{9564825}. OpenCDA-MARL provides a reproducible evaluation suite with standardized interfaces, baselines, and physically grounded traffic scenarios.

OpenCDA-MARL introduces technical components tailored for realistic multi-agent intersection coordination, including a TTC-augmented observation model for proactive collision awareness, a cooperative reward formulation aligned with collision risk, and an LSTM-based context encoder for permutation-invariant multi-agent reasoning. The framework further provides standardized baselines, unified training infrastructure, and comprehensive evaluation metrics. Empirical analysis reveals clear algorithmic trade-offs, showing that robust exploration strategies can outperform richer state representations in high-density traffic, underscoring the importance of algorithm design over state complexity in realistic AIM settings. The primary contributions of this work are:

\begin{enumerate}
    \item \textbf{First Comprehensive MARL Benchmark}: A publicly released, CARLA-integrated platform for reproducible AIM research featuring realistic vehicle dynamics, sensing, and V2X communication constraints.
    \item \textbf{Novel TTC-Augmented State Representation}: Physics-based TTC prediction incorporated into a structured observation model, enabling proactive and safety-aware MARL policies.
    \item \textbf{Cooperative Reward Shaping}: A reward design linked to TTC-derived risk signals, encouraging temporal clearance and yielding behavior without relying solely on sparse collision penalties.
    \item \textbf{Permutation-Invariant Multi-Agent Context Encoder}: An LSTM-based encoding mechanism with distance-sorted neighbor sequences applied consistently across MATD3, MASAC, and MAPPO for fair multi-agent comparison.
    \item \textbf{Comprehensive Baselines and Realistic Evaluation}: Standardized controllers and diversified MARL baselines with systematic experiments that expose limitations of current algorithms under realistic traffic density.
\end{enumerate}

\section{Related Works}

\subsection{Autonomous Intersection Management Approaches}

Intersection management broadly categorizes into traffic light phase control, centralized signal-free control, and decentralized control, evolving from traditional fixed-phase systems to sophisticated autonomous coordination mechanisms.

\textbf{Traffic Light Phase Control} improves upon traditional fixed-duration signal phases by dynamically adjusting phase durations. Using traffic data, optimization-based \cite{SUN2017121} \cite{WEI2024e30657} \cite{Wang2024} and RL-based systems \cite{genders2016usingdeepreinforcementlearning} \cite{electronics10192363} \cite{zhu2025deepreinforcementlearningtraffic} offer a cost-effective method to decrease average travel time. With the development of V2V and V2I communication, signal-free intersection control can achieve greater efficiency.

\textbf{Centralized Signal-Free} Control replaces traffic lights with central intersection managers. Each vehicle communicates its state information (position, speed, acceleration, capabilities), and the manager determines optimal coordination strategies. This approach can be divided into rule-based and optimization-based methods. Rule-based methods use simple coordination rules, exemplified by Dresner and Stone's reservation-based system with the first-come, first-served (FCFS) algorithm \cite{10.5555/1622655.1622672}. Optimization-based approaches maximize intersection throughput, such as the dynamic programming model developed by Mirheli et al., which uses stochastic look-ahead with Monte Carlo Tree Search, achieving a 59.4\%-83.7\% reduction in travel time compared with conventional strategies while avoiding incidents \cite{MIRHELI2018412}. Game-theoretic approaches model vehicle interactions as strategic processes that are resolved at Nash equilibria \cite{9261984}. Centralized training and centralized execution (CTCE) is an RL approach in this category.

\textbf{Decentralized Control} eliminates the cost and installation requirements of centralized managers. Wu et al. (2014) introduced decentralized approaches that do not require central controllers \cite{6747396}. MARL shifts from centralized management, in which each vehicle acts as an independent agent, using V2V communication and sensors to make coordinated decisions. MARL approaches to decentralized control include centralized training and decentralized execution (CTDE) and decentralized training and decentralized execution (DTDE)

\subsection{Multi-Agent Reinforcement Learning in AIM}

\textbf{CTCE} employs a single central controller to learn and execute the policy and to coordinate vehicle trajectories, thereby reducing the multi-agent problem to a single-agent system. Although CTCE may theoretically enable optimal coordination, it is impractical in real-world settings due to communication and computational challenges associated with scaling \cite{zhang2024multiagentreinforcementlearningautonomous}. \textbf{DTDE} is the most decentralized approach to MARL. Unlike CTCE, in both training and execution, each agent acts based on its local observations and rewards, rather than on a centralized state.

\textbf{CTDE} represents the dominant paradigm in cooperative MARL. A compromise between CTCE and DTDE, CTDE leverages centralized information during training to optimize joint strategies while maintaining decentralized execution for scalability \cite{amato2024introductioncentralizedtrainingdecentralized}. Recent advances in CTDE include the Cournot Policy Model, which enhances multi-agent learning by combining game theory and reinforcement learning with Hetero Variational Auto-Encoders \cite{LI2024120983}, and the Centralized Advising and Decentralized Pruning (CADP) framework, which mitigates independence assumptions through self-attention-based advising \cite{zhou2023centralized}. These build on established families such as VDN, QMIX, and QPLEX, decompose joint action-value functions, and use CTDE methods (MADDPG, COMA, MAPPO) that utilize centralized critics with decentralized actors \cite{yu2022}. Innovations include MARL-SGAT's spatiotemporal graph attention addressing intersection heterogeneity \cite{BIE2024104663} and CLlight's contrastive learning application in traffic signal control (TSC) \cite{FU2025125578}.

\textbf{Scalability and Coordination Challenges} limit most studies to small-scale scenarios due to computational constraints and training instability with larger agent populations. Real-world traffic systems inadequately capture reality due to V2X bandwidth limitations and latency constraints. Most simulation-based evaluations oversimplify by omitting packet loss, transmission delays, and signal interference. Many simulations lack realistic physics engines, failing to accurately replicate sensor perception and vehicle dynamics, which leads to idealized behaviors that deviate from real-world traffic. Decentralized MARL approaches address these problems by deploying multiple agents at each intersection under partial observability, rather than relying on centralized controllers.

\subsection{Simulation Platforms and Gaps}

Early studies employed microscopic traffic simulators such as Urban Mobility (SUMO) to evaluate signal-free coordination and reinforcement learning methods \cite{8569938, 10.1371/journal.pone.0235644, a15090326}. Other works relied on custom-built simulators or commercial software like VISSIM to model traffic interactions under varying conditions \cite{10.5555/1622655.1622672, MIRHELI2018412}. Notably, the lightweight MetaDrive simulator \cite{li2022metadrive} has been used to advance generalizable RL across numerous scenarios \cite{10650450}, \cite{electronics14050825}.

More recently, the CARLA simulator has provided a high-fidelity platform built on Unreal Engine, with 3D physics, detailed sensor modeling, and diverse environmental conditions \cite{pmlr-v78-dosovitskiy17a, s22218373}. While powerful, CARLA alone is limited for CDA: it struggles with large-scale traffic flows, models human-driven vehicles unrealistically, and lacks native multi-agent cooperation support. To address these challenges, the OpenCDA framework was developed as a generalized open-source CDA research ecosystem \cite{9564825}, supporting Docker-based deployment, enhanced HD map management, and real-time rasterization. It further enables modular cooperative perception through multi-sensor fusion and V2X communication. Despite advances in freeway platooning and cooperative merging, however, OpenCDA still lacks comprehensive intersection environments with multi-phase signals, mixed turning traffic, and pedestrian interactions, critical components for realistic CDA deployment.

In parallel, existing AIM benchmarks have primarily focused on simplified scenarios with perfect-information assumptions and deterministic vehicle models, thereby inadequately capturing deployment challenges such as sensor noise, communication delays, and mixed autonomy levels. To overcome these shortcomings, we propose \textbf{OpenCDA-MARL}, which extends OpenCDA with realistic intersection environments, standardized evaluation protocols, and systematic robustness testing, thereby providing a comprehensive foundation for advancing AIM research.

\begin{figure}[!htbp]
    \centering
    \includegraphics[width=0.48\textwidth]{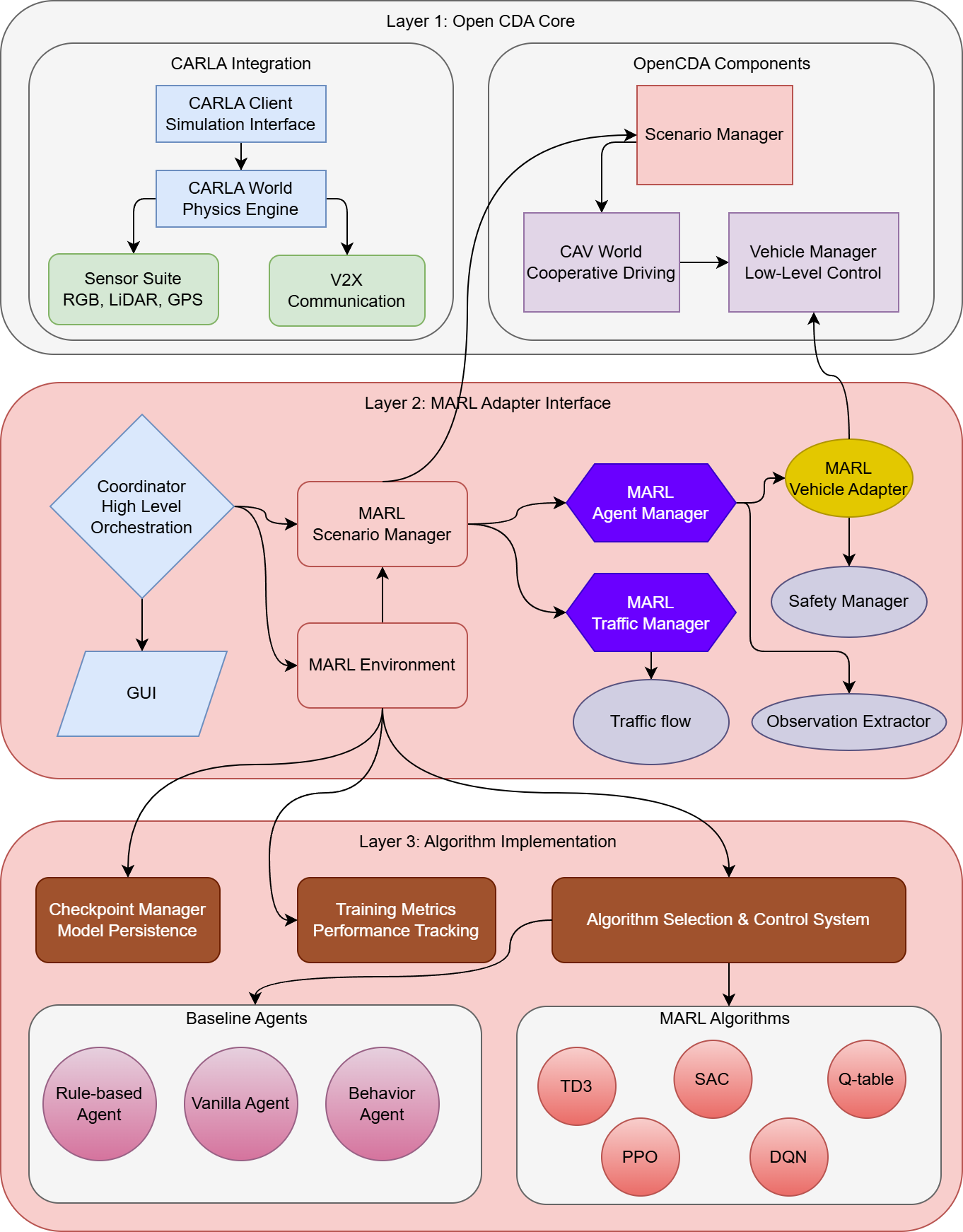}
    \caption{OpenCDA-MARL Three-Layer Architecture. Layer 1 (OpenCDA Core) provides inherited CARLA integration, vehicle dynamics, and sensor modeling. \textbf{Layers 2 \& 3 represent novel contributions}: Layer 2 (MARL Adapter) introduces standardized observation/action spaces, multi-agent coordination, and safety management; Layer 3 (Algorithm Implementation) provides MARL algorithms (MATD3, MADQN, MAPPO, MASAC) with TTC-augmented states, cooperative reward shaping, and LSTM-based context encoding for realistic intersection management.}
    \label{fig: arch}
\end{figure}

\section{SYSTEM DESIGN AND METHODOLOGY}

\subsection{OpenCDA-MARL Architecture}

OpenCDA-MARL adopts a three-layer modular architecture that preserves OpenCDA's core capabilities while seamlessly integrating MARL functionality. Figure \ref{fig: arch} illustrates the complete system architecture with verified component relationships.

\begin{itemize}
    \item \textbf{Layer 1: OpenCDA Core} maintains compatibility with OpenCDA (cooperative perception, V2X, scenario management), providing CARLA-based vehicle dynamics, sensor modeling (RGB, LiDAR, GPS), and V2X protocols with configurable latency/packet loss.

    \item \textbf{Layer 2: MARL Adapter} provides standardized observation/action spaces through three core components. MARLScenarioManager orchestrates scenario initialization, traffic flow generation, and environment stepping; 
    MARLAgentManager manages the agent lifecycle, coordinates MARL algorithm interfaces, and synchronizes multi-agent observations;  MARLVehicleAdapter bridges individual vehicles to the MARL decision-making, extracts observations, and translates actions into CARLA vehicle commands. Supporting modules include ObservationExtractor for sensor data processing and MARLSafetyManager for collision detection with episode termination.

    \item \textbf{Layer 3: Algorithm Implementation} supports MARL algorithms via CTDE: MADQN, MATD3, MASAC, MAPPO, plus non-learning baselines (rule-based, behavior-driven from BasicAgent, vanilla traditional agent). CheckpointManager handles model persistence; TrainingMetrics tracks rewards, success/collision rates.

\end{itemize}

\subsection{Framework Components}

\subsubsection{Realistic Environment} CARLA integration provides a physics-based simulation with accurate mass, inertia, and tire-friction parameters. Environmental control includes dynamic weather, lighting variations, surface friction, day/night cycles, precipitation (rain, fog), wind conditions, and surface material properties that affect vehicle dynamics. The framework features dedicated modules: traffic-flow generation, sensor emulation, V2X communication, and an interactive GUI, which together create a fully reproducible simulation environment.

\textbf{Traffic Flow Generation} implements sophisticated traffic modeling through the TrafficFlow class using Poisson distributions with configurable rates. Direction-based spawning ensures balanced traffic from all intersection approaches (North, South, East, West) with lane-specific distribution. Speed variations ($\pm20\%$) and middle-peak density modeling simulate realistic congestion patterns. Exact vehicle count matching ensures reproducible experimental conditions.

\textbf{Sensor and Communication Features} provide RGB cameras, 64-beam LiDAR, GPS with configurable noise, and 35\,m V2X communication with optional delay/loss modeling \cite{yaseen2024yolov8indepthexplorationinternal}. OpenCDA supports configurable noise injection and lag simulation, though baseline experiments use direct communication for reproducibility.

\begin{figure}[!htbp]
    \centering
    \includegraphics[width=0.47\textwidth]{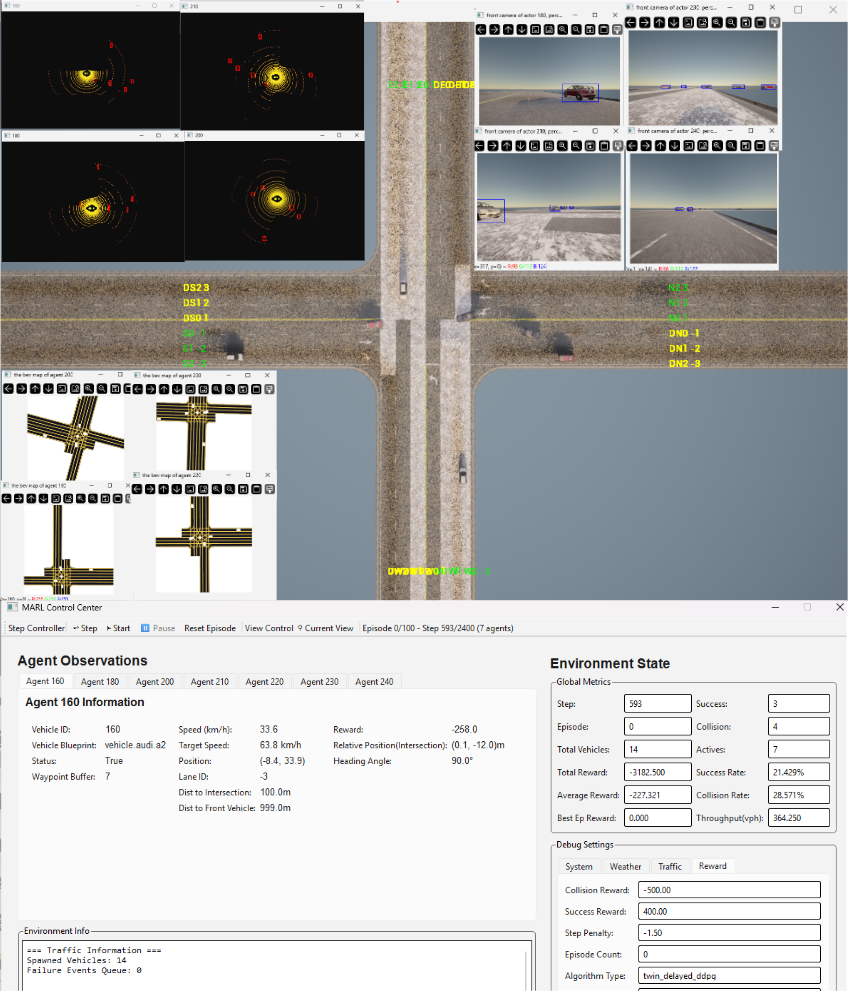}
        \caption{Simulation and GUI Monitoring System. The top panel shows a CARLA simulation of a four-way intersection, with vehicles spawned from North, South, East, and West approaches, using lane-specific distributions that reflect a Poisson‑based traffic‑flow model. It also includes a bird's-eye view (BEV) visualization and real-time sensor streams (RGB camera and LiDAR). The bottom panel presents a real-time GUI dashboard with agent-observation tabs and quantitative performance metrics, providing instant insight into episodes for rapid assessment of rewards, collision detection, traffic density inspection, and seamless episode control.}
    \label{fig: simulation}
\end{figure}

\textbf{GUI Monitoring System} provides real-time visualization through a multi-panel dashboard with tabbed, agent-specific observation panels, environment monitoring (weather, traffic density, performance indicators), Bird's Eye View (BEV) visualization, LiDAR rendering, RGB feeds, reward tracking, collision-detection alerts, and episode-management controls. Figure \ref{fig: simulation} demonstrates the integrated monitoring capabilities.

\subsubsection{Centralized Training with Decentralized Execution} 

Our implementation follows the centralized training with decentralized execution (CTDE) paradigm to address the combinatorial growth of the action space in multi-agent intersection scenarios. During training, a centralized critic processes joint observations from all agents, including their positions, velocities, and inferred intentions, while each agent retains a separate actor network. Experiences from all agents are collected in a shared replay buffer, and prioritized experience replay (PER), based on the temporal-difference error, is employed to improve sampling efficiency \cite{schaul2016prioritizedexperiencereplay}. This centralized training architecture enables coordinated value-function learning while preserving decentralized policy optimization. At execution time, each agent operates independently, selecting actions based solely on locally available observations and V2X-communicated information. Although OpenCDA supports simulation of communication noise and latency, our experiments use direct communication to establish a reproducible baseline. As a result, agents exploit coordination strategies learned during centralized training while maintaining fully independent, communication-constrained decision-making at runtime.

\subsubsection{Non-MARL Baselines and Simple Variants} OpenCDA-MARL provides two non-learning baselines and one simplified MARL variant for comprehensive algorithm evaluation.

\textbf{Behavior-Driven Agent} utilizes physics-based trajectory control inherited from OpenCDA's BasicAgent, employing reactive collision avoidance and waypoint following without learning components \cite{9564825}. The agent uses distance-based obstacle detection, speed-dependent safety margins, and basic gap acceptance for intersection crossing. This provides a deterministic non-learning baseline that operates purely on geometric calculations and predefined behavior rules from CARLA's autonomous driving stack.

\textbf{Rule-Based Agent} implements a modified Dresner-Stone autonomous intersection management protocol using deterministic reservation-based coordination \cite{10.5555/1622655.1622672}. Vehicles request time-space reservations before entering the intersection, with the central coordinator granting non-conflicting reservations. This provides a strong deterministic baseline without learning components.

\textbf{Vanilla MARL Agent} is a simplified MARL implementation that uses basic collision avoidance and lacks advanced features such as TTC-augmented states or sophisticated exploration strategies. The agent employs emergency braking when obstacles are detected within a speed-dependent threshold (5 meters base distance plus speed ratio extension), uses a collision time horizon of 1.5 seconds for hazard detection, and follows pre-planned waypoints without sophisticated coordination mechanisms. Vanilla demonstrates basic intersection navigation using a simple reinforcement learning environment as the basis for the MARL algorithm.

\subsubsection{Evaluation Metrics}
Primary performance metrics assess safety, efficiency, and operational robustness in intersection management.

\begin{itemize}
    \item \textbf{Success Rate} ($\mathcal{S}$): 
    $\mathcal{S} = \frac{N_{success}}{N_{total}} \times 100\%$, where $N_{success}$ represents vehicles reaching destinations without collision, and $N_{total} = N_{success} + N_{collision} + N_{timeout}$ includes all spawned vehicles. Episodes timeout at 2400 simulation steps (120 seconds at 20 fps). Vehicles remaining active at the timeout are counted separately from collisions but still contribute to the total count, without being counted as successes, thereby reducing the success rate. This design prevents policies from achieving artificially high metrics through excessive caution and ensures that success metrics reflect both safety and efficiency. This metric provides complete accountability by penalizing overly conservative policies that cause excessive delays.
    
    \item \textbf{Collision Rate} ($\mathcal{C}$): 
    $\mathcal{C} = \frac{N_{\text{collision}}}{N_{\text{total}}} \times 100\%$,  
    where $N_{\text{collision}}$ counts vehicle-to-vehicle impacts. As a safety-critical measure, lower values reflect stronger avoidance behavior and greater deployment readiness.
    
    \item \textbf{Throughput} ($\mathcal{T}$): 
    $\mathcal{T} = \frac{N_{success} \times 3600}{t_{sim}}$ vehicles per hour, where $t_{sim}$ is simulation duration in seconds. This metric quantifies the economic value of intersection management systems by measuring traffic-flow efficiency across varying density levels.
    
\end{itemize}

To complement these core indicators, a suite of secondary metrics provides additional evaluation for the MARL algorithm. The framework records comprehensive training metrics, including episode rewards, cumulative returns, and convergence statistics, which enable detailed analysis of learning progress. Actor and critic network loss values are logged throughout training to monitor policy optimization and value function approximation accuracy. Policy entropy measurements provide insights into exploration behavior and learning stability, while training-episode statistics track the evolution of performance throughout the learning process.

\subsection{Technical Contributions Beyond OpenCDA}

We explicitly distinguish inherited OpenCDA capabilities from novel OpenCDA-MARL contributions. Table \ref{tab:novelty} provides a comprehensive breakdown of component ownership across the framework.

\begin{table}[!ht]
\centering
\caption{Component Attribution: OpenCDA (Inherited) vs. OpenCDA-MARL (New)}
\label{tab:novelty}
\begin{tabular}{p{0.44\linewidth} p{0.48\linewidth}}
\toprule
\textbf{OpenCDA (Inherited)} & \textbf{OpenCDA-MARL (New)} \\
\midrule
CARLA client integration & MARL algorithm suite: MADQN, MATD3, MAPPO, MASAC \\
Base vehicle dynamics & TTC-augmented state representation \\
Sensor stack & Physical Trajectory/TTC prediction \\
V2X communication framework & TTC-informed reward shaping \\
Scenario management base & LSTM multi-agent context encoder \\
Map assets and infrastructure & Smart replay buffers (PER) \\
\bottomrule
\end{tabular}
\end{table}

\subsubsection{TTC-Augmented Multi-Agent Observation Space}

Unlike distance-based representations, our framework explicitly models interaction risk by computing Time-to-Collision (TTC) for the $K=5$ nearest neighboring vehicles using physics-based trajectory prediction. Given the ego vehicle state $(\mathbf{p}_e, \mathbf{v}_e)$ and a neighboring vehicle $i$ with state $(\mathbf{p}_i, \mathbf{v}_i)$, TTC is obtained by solving
\(
\lVert \mathbf{p}_{rel} + t\,\mathbf{v}_{rel} \rVert^2 = r_{\text{collision}}^2,
\)
where $\mathbf{p}_{rel}=\mathbf{p}_i-\mathbf{p}_e$, $\mathbf{v}_{rel}=\mathbf{v}_i-\mathbf{v}_e$, and $r_{\text{collision}}=4$m. The smallest positive root defines TTC, enabling proactive collision awareness by predicting future proximity rather than relying on instantaneous distance.

The complete 43-dimensional observation comprises an 8D ego state and a 35D representation of surrounding traffic. The ego state includes relative position to the intersection $(x_{rel},y_{rel})$, speed $v$, heading $\theta$, distance to the intersection $d_{int}$, distance to the leading vehicle $d_{front}$, a 4D one-hot lane encoding, and waypoint buffer count $n_{wp}$. Surrounding traffic is represented by the $K=5$ closest vehicles, sorted by Euclidean distance, each described by relative position $(x_r,y_r)$, relative velocity $(v_{rx},v_{ry})$, heading difference $\Delta\theta$, distance $d$, and TTC $\tau$. When fewer than $K$ vehicles are present, remaining slots are padded with safe default values (distance$=1.0$, TTC$=1.0$) to preserve fixed tensor dimensions. All features are normalized to $[-1,1]$ or $[0,1]$ for training stability.

\subsubsection{Cooperative Reward Shaping}

To promote cooperative behavior beyond collision avoidance, the reward is defined as
$r_t = r_{\text{base}} + r_{\text{yield}} + r_{\text{clearance}} + r_{\text{progress}}$.
A yielding bonus $r_{\text{yield}}=+0.5$ is applied when the minimum TTC falls below 3\,s and the ego vehicle reduces its speed by at least 5\,km/h, explicitly encouraging gap creation when nearby vehicles face collision risk. A clearance bonus $r_{\text{clearance}} = 0.3\cdot(v/v_{\max})$ is awarded when no vehicle is within 30\,m ahead, incentivizing efficient acceleration when the path is clear. In addition, near-miss events (TTC$<2$\,s without collision) are logged separately from the reward signal, enabling post-hoc safety analysis without altering learning dynamics.

\subsubsection{LSTM Multi-Agent Context Encoding}

Intersection scenarios involve a variable number of interacting vehicles, which complicates fixed-dimensional policy inputs. We address this using an LSTM-based context encoder that processes a distance-sorted sequence of nearby vehicle features. Vehicles are ordered by Euclidean distance so that the most relevant agents occupy consistent positions in the sequence, while missing entries are padded with safe defaults. The final LSTM hidden state is concatenated with the ego-vehicle state prior to the motion-planning MLP, thereby preserving ego-specific information while incorporating multi-agent context. This shared encoding architecture is used consistently across MATD3, MASAC, and MAPPO, ensuring fair comparison under identical observation processing. The resulting context vector captures both spatial relationships and short-term interaction dynamics among agents.

\begin{table}[!htbp]
  \centering
  \caption{MARL algorithm configurations and architectures.}
  \label{tab:algo_hyperparams}
  \setlength{\tabcolsep}{2pt}
  \scriptsize

  \begin{tabularx}{\columnwidth}{l c c c c c}
  \toprule
  \textbf{Parameter} & \textbf{MATD3} & \textbf{MATD3} & \textbf{MADQN} & \textbf{MAPPO} & \textbf{MASAC} \\
  \midrule
  State Dim       & 43D & 8D & 8D & 8D & 8D \\
  Action Space    & [10,65] & [10,65] & Discrete(4) & [10,65] & [10,65] \\
  LSTM Hidden     & 256 & 256 & 256 & 128 & 128 \\
  Actor Nets      & [512,256] & [512,256] & \NA & [256,256] & [256,256] \\
  Critic Nets     & [512,256] & [512,256] & [256,128] & [256,256] & [256,256] \\
  \midrule
  Actor LR & $1\times10^{-4}$ & $1\times10^{-4}$ & \NA & $3\times10^{-4}$ & $3\times10^{-4}$ \\
  Critic LR & $1\times10^{-3}$ & $1\times10^{-3}$ & $1\times10^{-3}$ & $3\times10^{-4}$ & $3\times10^{-4}$ \\
  $\tau$ (soft update) & 0.005 & 0.005 & \NA & \NA & 0.005 \\
  Replay Buffer & 100k & 100k & 25k & On-policy & 25k \\
  Batch Size & 256 & 256 & 256 & 32 & 256 \\
  \midrule
  Paradigm & \textit{Off-policy} & \textit{Off-policy} &\textit{Off-policy} & \textit{On-policy} & \textit{Off-policy} \\
  Action Type &\textit{Continuous} & \textit{Continuous} & \textit{Discrete} & \textit{Continuous} & \textit{Continuous} \\
  \bottomrule
  \end{tabularx}

  \vspace{2pt}
  \begin{minipage}{\columnwidth}
  \scriptsize
  \textit{Notes:} MATD3-43D uses 43D state (8D ego + 35D nearby vehicles). Actor/Critic Nets: show hidden-layer dimensions. All continuous-action algorithms use $a_{\min}=10$ km/h to prevent freeze behavior, except MASAC ($a_{\min}=0$     
  for full yielding capability). MADQN uses 4 discrete speed actions: [15, 30, 45, 60] km/h.
  \end{minipage}
\end{table}

\section{EXPERIMENTAL SETUP AND BASELINE RESULTS}

\subsection{Training Hyperparameters and Evaluation Scenarios}

\textbf{Algorithm Configurations.} Table~\ref{tab:algo_hyperparams} presents algorithm-specific hyperparameters tuned for intersection coordination. MATD3 employs a 43-dimensional TTC-augmented state representation with continuous speed control ([10,65] km/h), utilizing an LSTM encoder (128 hidden units) for multi-agent context processing. In contrast, MADQN, MAPPO, and MASAC use simplified 8-dimensional states with either discrete actions (MADQN: 4 speed levels) or continuous control (MAPPO/MASAC: [10,65] km/h). Network architectures vary by algorithm: MATD3 uses networks ([512,256] layers) while MAPPO and MASAC employ simpler architectures ([256,256] layers) to compensate for reduced state dimensionality. Learning rates, replay buffer sizes, and batch sizes are algorithm-specific: off-policy methods (MATD3, MADQN, MASAC) use experience replay (25k-50k transitions), whereas MAPPO operates on-policy with smaller batches (32 samples). All continuous-action algorithms enforce minimum speed constraints ($a_{\min}=10$ km/h) to prevent freezing behavior.

\begin{figure}[!htbp]
    \centering
    \includegraphics[width=0.495\textwidth]{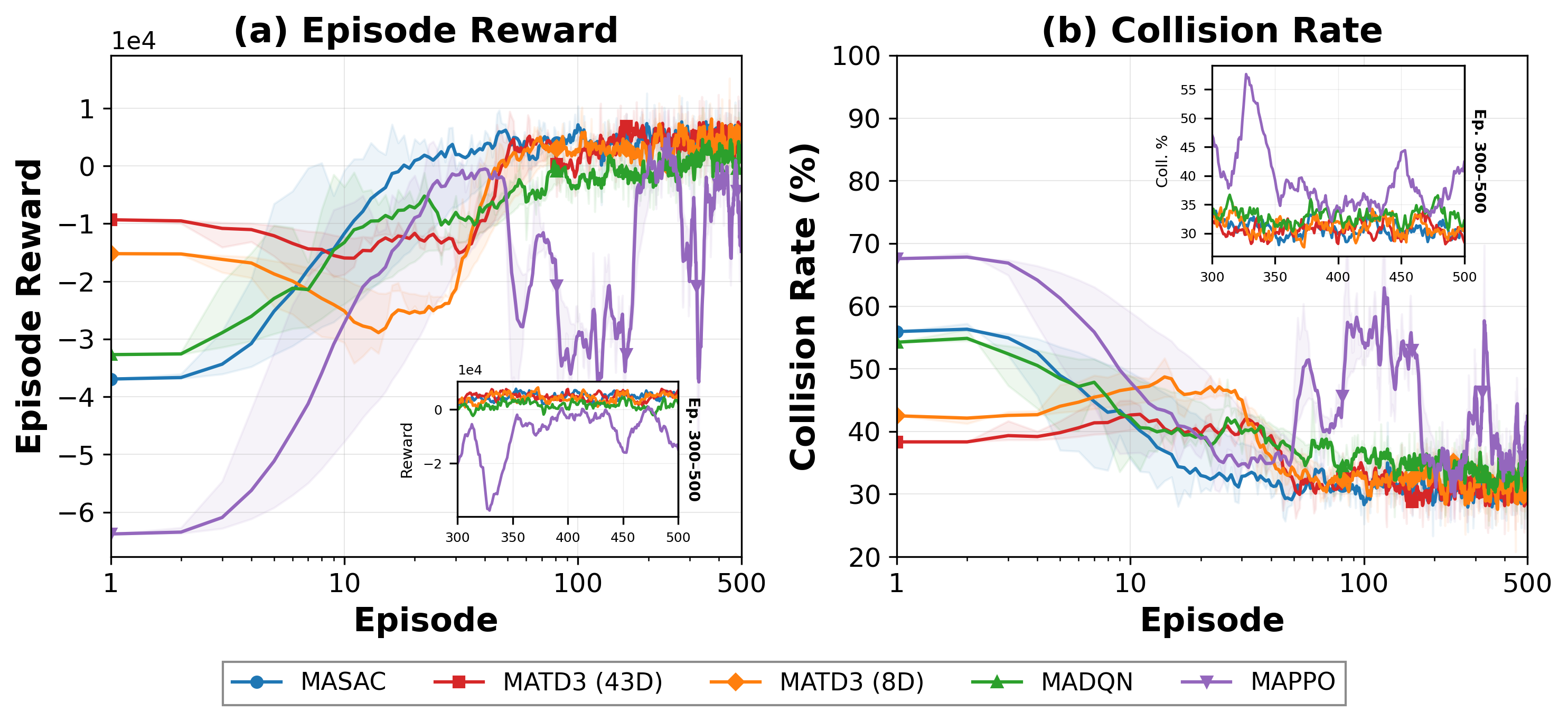}
    \caption{Training convergence for MARL algorithms at 300~vph over 500 episodes (log-scale x-axis). \textbf{(a)}~Episode rewards and \textbf{(b)}~collision rates; insets show linear-scale detail for episodes 300--500, confirming convergence stability.}
    \label{fig:sac_td3_training}
\end{figure}

\begin{figure}[!htbp]
    \centering
    \includegraphics[width=0.495\textwidth]{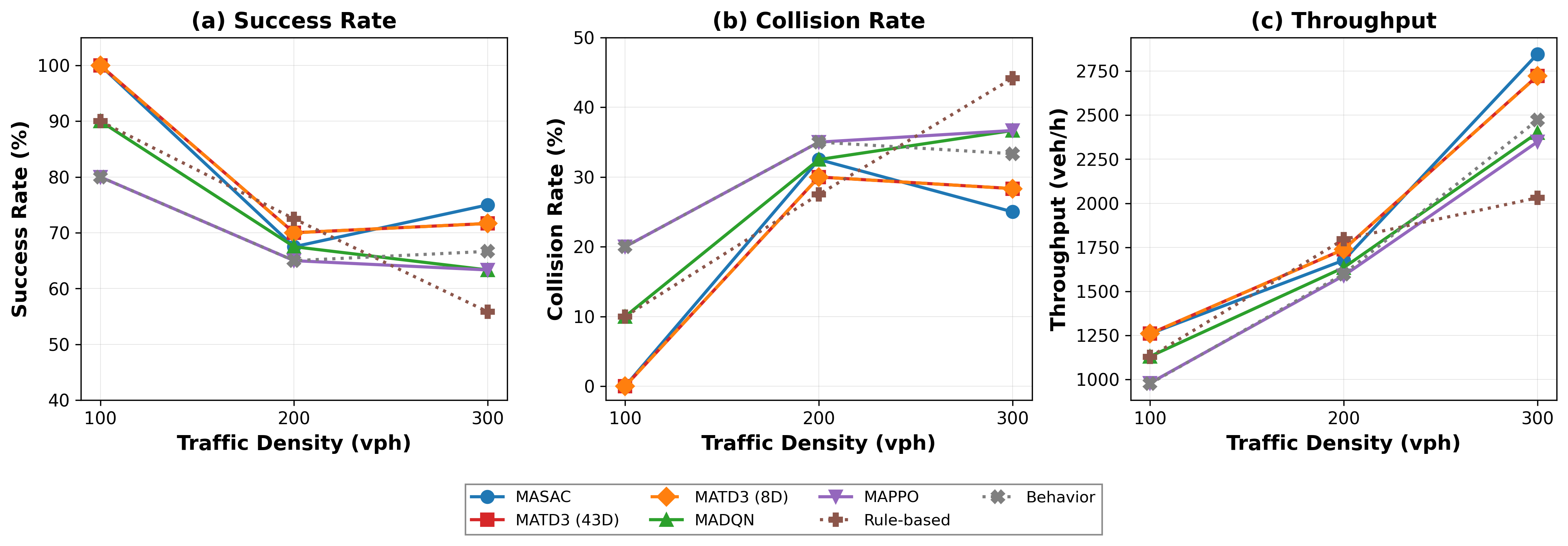}
    \caption{Algorithm performance across traffic densities (100/200/300~vph). \textbf{(a)}~Success rate, \textbf{(b)}~collision rate, and \textbf{(c)}~throughput for MARL algorithms and non-learning baselines. Detailed numerical comparisons are provided in Table~\ref{tab:comprehensive_benchmark} and Section~IV-B.}
    \label{fig:combined_density}
\end{figure}

\textbf{Evaluation Scenarios.} All experiments utilize a standardized four-way unsignalized intersection (3.5m lane widths, 400$m^2$ conflict zone) with pregenerated traffic scenarios at three density levels: 100 vph (light), 200 vph (medium), and 300 vph (high). Each scenario comprises 80-120 vehicles, with balanced directional distribution across straight-through, right-turn, and left-turn movements. Vehicles spawn 56m from intersection center with target speeds of 35-50 km/h including $\pm20$\% variation for realism. All MARL algorithms are trained for 500 episodes with performance evaluation on identical pregenerated scenarios to ensure reproducible comparisons. The framework tracks episode rewards, success/collision rates, and throughput metrics across training runs.

\textbf{Training Convergence.} Figure~\ref{fig:sac_td3_training} demonstrates distinct learning characteristics across algorithms. Training curves reveal that all algorithms achieve positive learning progression, with MASAC converging most rapidly (reaching $\geq$70\% success within the first few episodes), followed by MATD3 and MADQN. The log-scale visualization emphasizes early-stage learning dynamics, showing that MARL policies adapt quickly in initial episodes before stabilizing. Collision rates decrease consistently across training for all algorithms, demonstrating continuous safety improvements despite challenging traffic density (300 vph). These convergence patterns inform the comparative evaluation presented in subsequent sections.

\begin{table}[!htbp]
\centering
\caption{Benchmark results across traffic densities (100/200/300 vph).}
\label{tab:comprehensive_benchmark}
\setlength{\tabcolsep}{2pt}
\renewcommand{\arraystretch}{1.05}
\scriptsize

\begin{tabularx}{\columnwidth}{l|YYY|YYY|YYY}
\toprule
\multirow{2}{*}{\textbf{Algorithm}} 
    & \multicolumn{3}{c|}{\textbf{100 vph}} 
    & \multicolumn{3}{c|}{\textbf{200 vph}} 
    & \multicolumn{3}{c}{\textbf{300 vph}} \\
& \textbf{S\%} & \textbf{C\%} & \textbf{T} 
& \textbf{S\%} & \textbf{C\%} & \textbf{T} 
& \textbf{S\%} & \textbf{C\%} & \textbf{T} \\
\midrule

\multicolumn{10}{l}{\textit{MARL Algorithms (500 episodes training):}} \\

MADQN (8D)  
& 90.0 & 10.0 & 1130 
& 67.5 & 32.5 & 1635 
& 63.3 & 36.7 & 2400 \\

MAPPO (8D)
& 80.0 & 20.0 & 980
& 65.0 & 35.0 & 1589
& 63.3 & 36.7 & 2349 \\

MASAC (8D)  
& \textbf{100.0} & \textbf{0.0} & \textbf{1259}
& 67.5 & 32.5 & 1677 
& \textbf{75.0} & \textbf{25.0} & \textbf{2847} \\

MATD3 (8D)
& \textbf{100.0} & \textbf{0.0} & \textbf{1260} 
& \textbf{70.0}  & \textbf{30.0} & \textbf{1739} 
& 71.7  & 28.3 & 2721 \\

MATD3 (43D) 
& \textbf{100.0} & \textbf{0.0} & \textbf{1260}
& \textbf{70.0}  & \textbf{30.0}   & \textbf{1739} 
& 71.7 & 28.3 & 2723 \\

\midrule
\multicolumn{10}{l}{\textit{Non-learning Baselines:}} \\

Rule-based 
& 90.0 & 10.0 & 1128 
& \textbf{72.5} & \textbf{27.5} & \textbf{1795} 
& 55.8 & 44.2 & 2031 \\

Behavior    
& 80.0 & 20.0 & 976 
& 65.0 & 35.0 & 1599 
& 66.7 & 33.3 & 2472 \\

\bottomrule
\end{tabularx}

\vspace{2pt}
\scriptsize
\textit{Note:} S = Success, C = Collision, T = Throughput (veh/h). 
\end{table}

\subsection{Multi-Algorithm Comparison Across Traffic Densities}

Table~\ref{tab:comprehensive_benchmark} and Fig.~\ref{fig:combined_density} summarize MARL and baseline performance across traffic densities from 100 to 300~vph, revealing three consistent performance trends.

\textbf{MARL vs. Baseline Performance.} At light traffic (100~vph), MASAC and MATD3 achieve perfect success (100\%) with zero collisions and 1260veh/h throughput, outperforming all non-learning baselines. As density increases, learned policies maintain a clear advantage: at 300 vph, MASAC achieves 75\% success and 2847 veh/h, exceeding MATD3 (71.7\%), MADQN (63.3\%), and all classical baselines (Behavior: 66.7\%; Rule-based: 55.8\%). The 34.4\% relative performance gap between MASAC and rule-based at 300~vph highlights MARL’s adaptability under congestion.

\textbf{Impact of State Representation.} MATD3's TTC-augmented 43D state yields a 13\% improvement over MADQN's 8D state at 300~vph, confirming the value of TTC-based risk modeling. However, SAC operating in the same compact 8D state as MADQN, outperforms MATD3 by 4.6\%, indicating that algorithmic robustness (maximum-entropy exploration) can compensate for reduced state dimensionality. This indicates that representation richness alone does not guarantee superior performance.

\textbf{Throughput and Safety Trade-offs.} MASAC achieves the highest throughput (2847~veh/h) at 300~vph, improving over rule-based by 40.2\%. Despite strong flow efficiency, MARL algorithms still exhibit elevated collision rates (25-36.7\%), suggesting a need for stronger safety constraints, improved exploration strategies, or hierarchical reward structures.

Overall, results show that while MARL substantially outperforms deterministic controllers at high density, significant challenges remain in reducing collision rates and stabilizing behavior at intermediate densities.

\subsection{MARL Algorithm Implementation}

Our implementation builds upon the advRAIM framework with a five-layer feedforward motion planner and LSTM-based temporal encoders that output continuous speed-control actions in the range [10,65] km/h \cite{9762548}. Proximity-sorted multi-agent observations are processed by the LSTM to capture dynamic traffic interactions, while the state representation integrates ego-vehicle kinematics, intersection geometry (relative distance, heading, lane position), and time-to-collision (TTC) estimates for nearby vehicles. Centralized training employs a shared replay buffer with prioritized experience replay (PER), which emphasizes safety-critical near-collision events \cite{schaul2016prioritizedexperiencereplay}. At the same time, execution remains fully decentralized, with agents acting on local observations supplemented by V2X-shared information within a 35m communication range. We adopt actor-critic methods (TD3, SAC, PPO) rather than value-decomposition approaches (VDN, QMIX, QPLEX) because the latter rely on the Individual-Global-Max (IGM) principle, which assumes that greedy action selection over Individual value functions yields globally optimal joint actions \cite{son2019qtran}. This assumption frequently conflicts in autonomous intersection scenarios, where optimal decisions, such as yielding or proceeding, depend on anticipating other agents’ future trajectories and intent, leading to non-monotonic joint value functions. Actor-critic methods avoid these factorization constraints by directly learning stochastic policies conditioned on joint observations, thereby capturing conditional dependencies, temporal coordination, and cooperative behaviors that are essential for realistic intersection management.

\textbf{MASAC Implementation:} We implement Soft Actor-Critic with maximum-entropy reinforcement learning, optimizing both task reward and policy entropy to encourage exploration \cite{pmlr-v80-haarnoja18b}. The actor network outputs a stochastic Gaussian policy with twin Q-function critics to mitigate overestimation bias. Despite using simplified 8D state representation (without full TTC features), MASAC achieves superior performance (75\% success at 300 vph) through enhanced exploration in continuous action space.

\textbf{MAPPO Implementation:} Multi-Agent Proximal Policy Optimization extends MAPPO to multi-agent settings with a centralized value function and decentralized policies \cite{yu2022}. The implementation employs clipped surrogate objectives to ensure stable policy updates and Generalized Advantage Estimation (GAE) to reduce variance.

\section{CONCLUSIONS AND FUTURE WORK}

This paper introduced OpenCDA-MARL, the first open-source benchmark for MARL-based autonomous intersection management that integrates OpenCDA with CARLA to provide realistic vehicle dynamics, sensing, V2X communication, and standardized evaluation. Key contributions include a TTC-augmented observation model for proactive collision awareness, a cooperative risk-aware reward formulation, and an LSTM-based multi-agent context encoder for spatiotemporal interaction modeling.

Comprehensive evaluation across MARL algorithms (MA-SAC/TD3/DQN/PPO) and classical baselines shows that MASAC achieves perfect success at light traffic and maintains 75\% success at 300~vph using a compact 8D state, outperforming MATD3’s richer 43D TTC-augmented representation and all baselines. These results demonstrate that algorithmic robustness, particularly maximum-entropy exploration, can outweigh state complexity in realistic AIM settings. While MARL policies converge rapidly (within 4–8 episodes), persistent collision rates indicate that safety-aware learning remains a key challenge.

\textbf{Limitations and Future Work.} 
Current evaluations are limited to single-intersection scenarios with idealized communication, leaving simulation-to-reality gaps, mixed autonomy, and large-scale urban coordination unaddressed. Future work will focus on (i) scaling training via distributed and curriculum-based learning, (ii) extending to multi-intersection coordination using graph-based and hierarchical MARL, (iii) robustness evaluation under sensor noise and V2X latency, (iv) real-world validation through hardware-in-the-loop testing, and (v) broader educational and collaborative use through standardized benchmarks.

OpenCDA-MARL provides a modular and extensible foundation for studying scalability, robustness, and safety in multi-agent traffic coordination. The full framework, including datasets, training scripts, and evaluation protocols, is released as open source at \url{https://github.com/radar-lab/OpenCDA-MARL}.

\bibliographystyle{IEEEtran}
\bibliography{references}
\end{document}